\documentclass[letterpaper]{article}
\usepackage{aaai2027}
\usepackage[hyphens]{url}
\usepackage{graphicx}
\usepackage{natbib}
\usepackage{caption}
\usepackage{algorithm}
\usepackage{algorithmic}

\usepackage{newfloat}
\usepackage{listings}
\DeclareCaptionStyle{ruled}{labelfont=normalfont,labelsep=colon,strut=off}
\floatstyle{ruled}
\newfloat{listing}{tb}{lst}{}
\floatname{listing}{Listing}

\usepackage{booktabs}

\usepackage{amsmath}
\usepackage{multirow}
\usepackage{pifont}
\newcommand{\cmark}{\ding{51}}
\newcommand{\xmark}{\ding{55}}
\usepackage{subcaption}
\usepackage[table]{xcolor}
\usepackage{tikz}
\usepackage{pgfplots}
\pgfplotsset{compat=1.18}
\usepackage{amsfonts}
\usepackage{booktabs}
\usepackage{makecell}
\usepackage{float}
\usepackage{algorithm}
\usepackage{algorithmic}
\usepackage{amsthm}
\usepackage{amssymb}

\newcommand{\meanstd}[2]{#1\mbox{\scriptsize$\pm #2$}}
\newcommand{\bestmeanstd}[2]{\mathbf{#1}\mbox{\scriptsize$\mathbf{\pm #2}$}}
\usepackage{tabularx}
\usepackage{array}
\title{Task-State-Free Class-Incremental Learning via Structured Core Evolution}

\author {
    Jialin Wu\textsuperscript{\rm 1},
    Jian Sun\textsuperscript{\rm 2}\corresponding,
    Jian Yang\textsuperscript{\rm 1},
    Jiajun Wen\textsuperscript{\rm 1},
    Zhiyong Yu\textsuperscript{\rm 1}\corresponding
}
\affiliations {
    \textsuperscript{\rm 1}Rocket Force University of Engineering\\
    \textsuperscript{\rm 2}School of Mathematics and Statistics, Xi’an Jiaotong University\\

    wujialin11@nudt.edu.cn, jiansun@xjtu.edu.cn,
    yangjian@nudt.edu.cn, 
    wenjiajun11@nudt.edu.cn,  yutouzy@163.com
}

\newcommand{\methodname}{\textsc{SPACE}}

\let\oldappendix\appendix
\renewcommand{\appendix}{\oldappendix
    \appendixnumbering
    \setcounter{secnumdepth}{3}}

\providecommand{\appendixnumbering}{}

\begin{document}

\maketitle

\begin{abstract}
Class-incremental learning (CIL) with pretrained models (PTMs) often mitigates forgetting by retaining auxiliary task-induced state across sessions. Such state may take the form of retrievable prompt collections, subspace memories, or importance statistics. In this paper, we study task-state-free CIL, a stricter setting in which the current model is the only sequence-dependent state carried across sessions. After each session, the learned weight update is added to the current model, and all session-local parameters are discarded. The evolving model must therefore preserve prior knowledge while learning new classes. We address this challenge with SPACE, a structured parameterization of session-wise weight updates. SPACE adapts the model primarily through multiplicative evolution of diagonal coefficients. A sparse set of gradient-guided pairwise couplings complements this evolution with controlled off-diagonal flexibility. Across standard benchmarks, SPACE remains competitive with strong PTM-based CIL methods while retaining no auxiliary task-induced state and training substantially fewer parameters. These results demonstrate that competitive continual adaptation can be sustained by a single evolving model without auxiliary task-induced state.
\end{abstract}

\begin{links}
    \link{Code}{https://github.com/CREAHDD/SPACE}
\end{links}

\section{Introduction}
\label{sec:introduction}

Pretrained models have reshaped class-incremental learning (CIL), which learns new classes without test-time task identity ~\cite{vandeven2022three,masana2023cil}. Recent methods mitigate catastrophic interference through prompts, adapters, or low-rank updates without storing raw exemplars ~\cite{mccloskey1989catastrophic,l2p,dualprompt,codaprompt,lora}. Prompt-based methods preserve incremental knowledge in retrievable or composable prompt collections~\cite{l2p,dualprompt,codaprompt,wang2023hideprompt,gao2023lae}. Recent low-rank methods instead preserve branches, subspaces, or statistics for future sessions~\cite{zhang2023slca,zhou2024ease,inflora,sdlora, he2025cllora,liu2025lorasub,ewclora}. This state remains available even when bounded or unused at inference.

\begin{figure}[t]
    \centering
\includegraphics[width=0.95\columnwidth]
{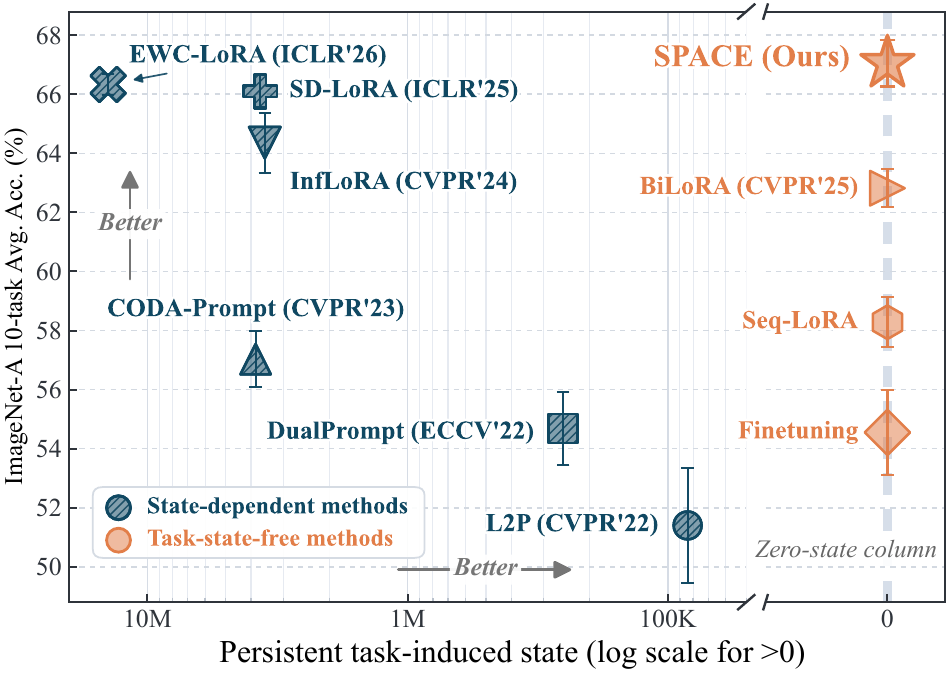}
    \caption{Accuracy versus persistent auxiliary task-induced state on ImageNet-A. \methodname{} retains no auxiliary task-induced state beyond the current model.}
    \label{fig:concept}
\end{figure}
This common assumption leaves a stricter question unresolved. \emph{Can continual learning proceed when the current model is the only sequence-dependent learned state carried across sessions?} We call this regime \emph{task-state-free} CIL. After each session, all adaptation is merged into a single model, while prompts, decomposed historical updates, subspace memories, importance statistics, and other auxiliary task-induced states are discarded. The next session thus starts from the updated model without auxiliary history.

The central difficulty is that removing historical state also removes the usual mechanisms for protecting previously learned knowledge. Two natural task-state-free choices are full-model fine-tuning and sequentially updating a shared low-rank residual, which we refer to as Seq-LoRA. Both can overwrite directions useful to earlier classes. Full-model fine-tuning permits unconstrained drift across the parameter space. Seq-LoRA repeatedly updates the same low-rank subspace across sessions. Conversely, strongly restricting the update improves stability but can leave insufficient freedom for new classes. Task-state-free CIL therefore requires an update parameterization that limits harmful interference while preserving enough plasticity for continual adaptation.

To control interference without overly restricting adaptation, we introduce \textbf{SPACE} (\textbf{S}tructured \textbf{P}arameterization for \textbf{A}daptive \textbf{C}ore \textbf{E}volution), a structured parameterization of session updates that can be merged into a single evolving model. SPACE performs most adaptation through multiplicative evolution of diagonal coefficients. It complements this diagonal evolution with a sparse set of gradient-guided \emph{structured tangent pairs}, which provide selected cross-coordinate interactions without forming an unconstrained dense update. In our default implementation, these coefficients are expressed in task-independent coordinates initialized from the pretrained SVD. All adaptation variables are session-local. After training, the resulting weight update is added to the current weights, and all session-local variables are discarded. The next session therefore starts from the updated model and fixed task-independent bases, with no auxiliary task-induced state. Continual knowledge is thus carried entirely by one evolving model.

Experiments on standard CIL benchmarks show that \methodname{} substantially improves over other task-state-free methods. Its accuracy and retention are also competitive with those of recent PTM-based CIL methods that retain auxiliary task-induced state. For a concrete example, Figure~\ref{fig:concept} plots accuracy on ImageNet-A~\cite{hendrycks2021imageneta} against the amount of auxiliary task-induced state retained by each method. Our analyses further distinguish coordinate choice from update structure. The exact coordinate basis has limited influence. In contrast, the support and coupling of coefficient updates substantially affect new-class adaptation and old-knowledge retention. 

Our contributions are threefold:
\begin{itemize}

\item We formulate \emph{task-state-free class-incremental learning}, where each session starts from the current model and task-independent information, with no auxiliary task-induced state.

    \item We introduce SPACE, a compact parameterization of updates in coordinate space that combines diagonal evolution with gradient-guided tangent pairs and merges every session update into a single evolving checkpoint.

    \item We show across four CIL benchmarks that SPACE achieves competitive performance relative to advanced state-dependent methods.
\end{itemize}

\section{Related Work}
\label{sec:related_work}
\paragraph{Pretrained-Model-Based CIL.}
Pretrained-model-based CIL largely freezes the backbone and retains task knowledge in several forms. L2P, DualPrompt, CODA-Prompt, and HiDe-Prompt retain prompt or router banks~\cite{l2p,dualprompt,codaprompt,wang2023hideprompt}. LAE, C-ADA, EASE, and CL-LoRA retain adapter or expert banks~\cite{gao2023lae,gao2024continualadapter,zhou2024ease,he2025cllora}. InfLoRA, SD-LoRA, and LoRA Subtraction retain historical subspaces or directions~\cite{inflora,sdlora,liu2025lorasub}, while EWC-LoRA stores parameter-importance statistics~\cite{ewclora}. HiDe-Prompt, SLCA, EASE, CL-LoRA, and LoRA Subtraction also retain class-feature statistics or prototypes~\cite{wang2023hideprompt,zhang2023slca, zhou2024ease,he2025cllora,liu2025lorasub}.

As summarized in Table~\ref{tab:task_state_forms}, most of these methods retain auxiliary task-induced state that is required when learning later sessions and is not contained in the current checkpoint alone. Our task-state-free setting instead allows only the current checkpoint and task-independent information. BiLoRA is a notable exception: its fixed Fourier bases and support assignment do not depend on learned task history, and its updates can be merged into the weights~\cite{bilora}. However, it separates sessions through randomly assigned, nearly orthogonal frequency supports, whereas \methodname{} performs sequential adaptation within shared coordinates derived from the pretrained SVD.
\begin{table}[t]
    \centering
    \footnotesize
    \setlength{\tabcolsep}{3pt}
    \renewcommand{\arraystretch}{1.05}
    \begin{tabularx}{\columnwidth}{
    @{}
    >{\raggedright\arraybackslash}p{0.48\columnwidth}
    >{\raggedright\arraybackslash}X
    @{}
}
\toprule
Auxiliary task-induced state & Representative CIL methods \\
\midrule
Prompt/router bank
& L2P, DualPrompt, CODA-Prompt, HiDe-Prompt \\

Adapter/expert bank
& LAE, C-ADA, EASE, CL-LoRA \\

Historical subspace/directions
& InfLoRA, SD-LoRA, LoRA Subtraction \\

Parameter-importance statistics
& EWC-LoRA \\

Feature/prototype statistics
& HiDe-Prompt, SLCA, EASE, CL-LoRA, LoRA Subtraction \\

\textbf{Free} 
& BiLoRA; \methodname{} (ours) \\
\bottomrule
\end{tabularx}
\caption{
    Forms of auxiliary task-induced state retained across sessions and representative PTM-based CIL methods. 
}
    \label{tab:task_state_forms}
\end{table}

\paragraph{Spectral and Geometric Adaptation.}
Spectral parameter-efficient fine-tuning (PEFT) methods operate in the geometry of pretrained weights. Some modify singular components or fix singular vectors ~\cite{spectraladapter,meng2024pissa,svft,ditask}, whereas others introduce magnitude--direction, orthogonal, or rotational transformations ~\cite{liu2024dora,liu2024boft,frod}. Continual variants merge spectral updates, protect principal subspaces, or balance low-rank spectra~\cite{svfcl,keeplora,spectralimbalance}. Unlike these methods, \methodname{} targets general CIL by merging diagonal evolution with sparse cross-coordinate tangent updates.

\section{Method}
\label{sec:method}

\begin{figure*}[t]
    \centering
    \includegraphics[width=\textwidth]{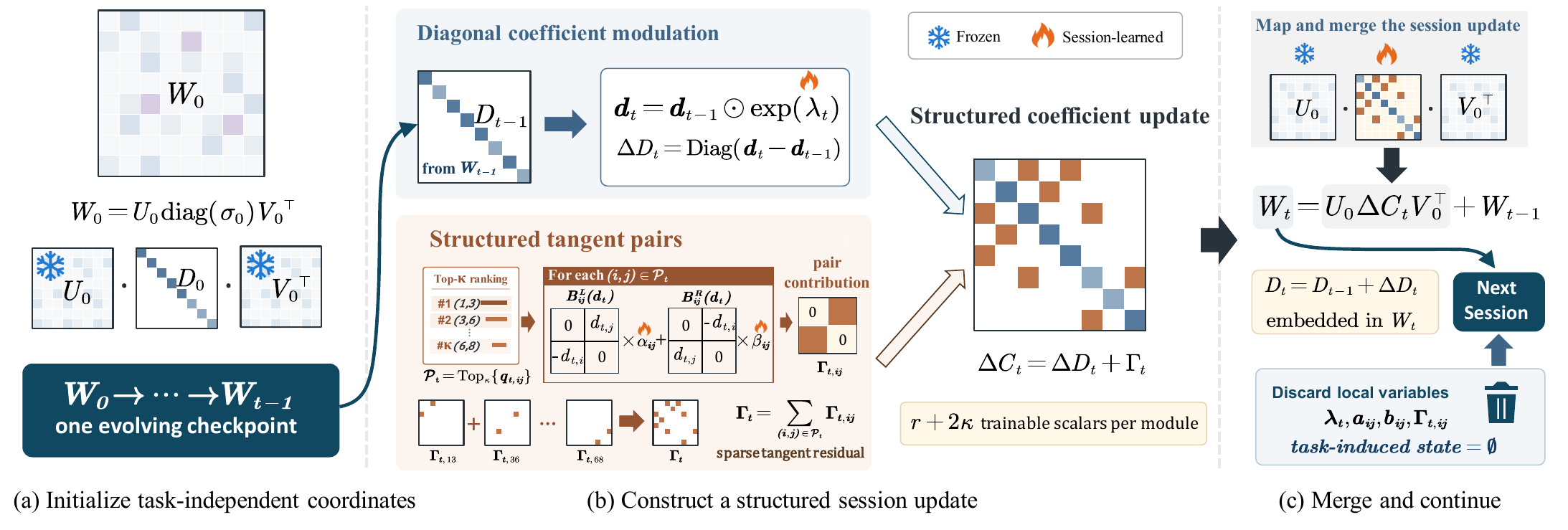}
    \caption{
    Overview of \methodname{}. The pretrained SVD initializes a task-independent coordinate frame. At each session, SPACE constructs a compact coefficient update through multiplicative diagonal modulation and sparse gradient-guided tangent pairs, maps the update back to weight space, and merges it into the evolving checkpoint. All session-local variables are then discarded.
    }
    \label{fig:overview}
\end{figure*}

\subsection{Problem Setup and the Task-State-Free Constraint}
We consider rehearsal-free CIL over sessions $\mathcal{D}_t=\{(x_i^t,y_i^t)\}_{i=1}^{n_t}$ with disjoint class sets $\mathcal{Y}_i\cap\mathcal{Y}_j=\varnothing$ for $i\neq j$. At test time, predictions are made over $\mathcal{Y}_{1:t}=\bigcup_{\tau=1}^t\mathcal{Y}_\tau$ without task identity. Let $\theta_t=(\Theta_t,\psi_t)$ contain all persistent learned model parameters after session $t$, $s_t$ denote any additional auxiliary state induced by the observed sessions, and $\xi_0$ denote fixed task-independent side information. A general learner uses a session-wise update rule $\operatorname{Upd}$ and a task-agnostic prediction rule $\operatorname{Pred}$:
\begin{equation}
\begin{aligned}
(\theta_t,s_t)
&=\operatorname{Upd}(\theta_{t-1},s_{t-1},\mathcal D_t;\xi_0),\\
\widehat y
&=\operatorname{Pred}(x;\theta_t,s_t).
\end{aligned}
\end{equation}

We call a learner \emph{task-state-free} if $\forall t,\quad s_t=\varnothing$. The constraint applies to auxiliary task-induced state. Session boundaries may still be provided during training. The learner then reduces to
\begin{equation}
\begin{aligned}
\theta_t
&=\operatorname{Upd}(\theta_{t-1},\mathcal{D}_t;\xi_0),\\
\widehat y
&=\arg\max_{c\in\mathcal{Y}_{1:t}}
\bigl[h_{\psi_t}(f_{\Theta_t}(x))\bigr]_c .
\end{aligned}
\end{equation}
Thus, prior sessions can affect future learning and inference only through the current checkpoint $\theta_t$.

Accordingly, \methodname{} treats each session as a temporary adaptation process whose outcome is ultimately absorbed into the checkpoint. To meet this constraint, \methodname{} performs session-wise adaptation in a shared coordinate system derived from the pretrained SVD. As illustrated in Figure~\ref{fig:overview}, it combines diagonal coordinate evolution with gradient-selected tangent updates, merges the resulting weight change into the checkpoint, and then discards all session-local variables. The following subsections introduce the shared coordinates, the structured update parameterization, and the training and checkpoint update in detail.

\subsection{Shared Coordinates from the Pretrained SVD}
\label{sec:spectral_coordinates}

\methodname{} adapts a selected set of linear weight matrices in a pretrained vision model. Let $\mathcal{A}$ denote the index set of adapted linear modules. For each $\nu\in\mathcal{A}$, the corresponding pretrained weight $W_{\nu,0}\in\mathbb{R}^{d_{\mathrm{out}}\times d_{\mathrm{in}}}$ admits the SVD
\begin{equation}
    W_{\nu,0}
    =
    U_\nu D_{\nu,0}V_\nu^\top,
    \qquad
    D_{\nu,0}
    =
    \operatorname{Diag}(\boldsymbol{\sigma}_{\nu,0}).
    \label{eq:pretrained_svd}
\end{equation}
In the default implementation of \methodname{}, $U_\nu$ and $V_\nu$ are derived solely from the pretrained weights $W_{\nu,0}$. We regard the adapted-module set $\mathcal A$ and the fixed SVD bases as the task-independent side information $\xi_0$. They remain unchanged throughout the incremental sequence. Since the same construction is applied independently to every $\nu\in\mathcal{A}$, we suppress the module index in the following derivation.

At the beginning of session $t$, let $W_{t-1}$ denote the corresponding matrix in the backbone $\Theta_{t-1}$ of checkpoint $\theta_{t-1}$. In the fixed singular-vector bases, the coefficient matrix and its diagonal are
\begin{equation}
\begin{aligned}
    C_{t-1}
    =
    U^\top W_{t-1}V, \qquad
    \boldsymbol{d}_{t-1}
    =
    \operatorname{diag}(C_{t-1}).
\end{aligned}
\label{eq:current_coordinates}
\end{equation}
We refer to $C_{t-1}$ as the coordinate-space \emph{core}. For $t>1$, $C_{t-1}$ is generally non-diagonal, and $\boldsymbol{d}_{t-1}$ denotes its diagonal coefficients rather than the singular values of $W_{t-1}$.
Prior off-diagonal updates already reside in $W_{t-1}$ and need not be reconstructed from session-specific variables.

\subsection{SPACE Update Parameterization}
\label{sec:session_adaptation}

As illustrated in Figure~\ref{fig:overview}(b), each session constructs a coordinate-space update with two complementary components: a diagonal modulation term $\Delta D_t$ and a sparse structured tangent term $\Gamma_t$. The resulting weight used during session optimization is
\begin{equation}
    \widetilde{W}_t
    =
    W_{t-1}
    +
    U\left(\Delta D_t+\Gamma_t\right)V^\top .
    \label{eq:space_overview}
\end{equation}
We next define the two components and describe how the sparse support of $\Gamma_t$ is selected. This support is chosen once at session start and fixed during optimization.

\paragraph{Diagonal coordinate modulation.}
Given the current diagonal coefficients $\boldsymbol{d}_{t-1}$, we optimize a session-local log-scale vector $\boldsymbol{\lambda}_t$ and set
\begin{equation}
    \boldsymbol{d}_t
    =
    \boldsymbol{d}_{t-1}\odot\exp(\boldsymbol{\lambda}_t).
    \label{eq:modulated_spectrum}
\end{equation}
The corresponding diagonal update is
\begin{equation}
\begin{aligned}
    \Delta D_t
    &=
    \operatorname{Diag}
    \left(
        \boldsymbol{d}_t-\boldsymbol{d}_{t-1}
    \right)
    \\
    &=
    \operatorname{Diag}
    \left(
        \boldsymbol{d}_{t-1}\odot
        \bigl(\exp(\boldsymbol{\lambda}_t)-\mathbf{1}\bigr)
    \right).
\end{aligned}
\label{eq:diagonal_residual}
\end{equation}
This parameterization preserves the sign of each diagonal coefficient. With $H_t=U^\top\nabla_W\mathcal{L}_tV$, its gradient is
\begin{equation}
    \frac{\partial\mathcal{L}_t}
    {\partial\lambda_{t,i}}
    =
    d_{t,i}H_{t,ii}.
    \label{eq:diagonal_gradient}
\end{equation}
Thus, the update scales with the coefficient magnitude.

\paragraph{Structured tangent pairs.}
Because the diagonal branch only rescales core coordinates independently, we introduce cross-coordinate plasticity through small Givens rotations on a sparse set of coordinate pairs~\cite{givens1958computation}. Exact rotations, however, are order-dependent when planes overlap and also change the diagonal. We therefore use their zero-angle tangents~\cite{edelman1998geometry}, which have zero diagonal and can be computed in parallel. For core dimension \(r\) and standard basis \(e_i\in\mathbb R^r\), define for each \(1\le i<j\le r\)
\begin{equation}
    \Omega_{ij}=e_i e_j^\top-e_j e_i^\top .
\end{equation}
\(\Omega_{ij}\in\mathfrak{so}(r)\) generates a rotation in the \((i,j)\)-coordinate plane~\cite{givens1958computation}. For \(\boldsymbol d\in\mathbb R^r\), its left- and right-acting tangent directions at zero rotation are~\cite{edelman1998geometry}
\begin{equation}
    B^L_{ij}(\boldsymbol d)
    =\Omega_{ij}\operatorname{Diag}(\boldsymbol d),
    \qquad
    B^R_{ij}(\boldsymbol d)
    =-\operatorname{Diag}(\boldsymbol d)\Omega_{ij}.
    \label{eq:pairwise_tangent_basis}
\end{equation}
Both have zero diagonal and thus complement the diagonal branch.

For a selected support \(\mathcal P_t\), the tangent update is
\begin{equation}
    \Gamma_t
    =
    \sum_{(i,j)\in\mathcal P_t}
    \left(
        \alpha_{t,ij}B^L_{ij}(\boldsymbol d_t)
        +
        \beta_{t,ij}B^R_{ij}(\boldsymbol d_t)
    \right).
    \label{eq:pairwise_update}
\end{equation}
Here \(\alpha_{t,ij}\) weights the left direction and \(\beta_{t,ij}\) the right. We select \(\mathcal P_t\) before optimizing these coefficients.

\paragraph{Gradient-guided support selection.}

Before session optimization, each adapted module selects a fixed support of $\kappa$ pairs. Let $\mathcal B_t^{\mathrm{sel}}\subseteq\mathcal D_t$ be a small selection batch, and let $\mathcal L_t^{\mathrm{sel}}$ denote the corresponding mean cross-entropy loss. The selection favors tangent pairs with the largest first-order influence on the session loss at initialization.

We perform support selection at the zero-update point $\boldsymbol\lambda_t=\mathbf 0$ and $\Gamma_t=\mathbf 0$. Hence, $\boldsymbol d_t=\boldsymbol d_{t-1}$ and $\widetilde{W}_t=W_{t-1}$. We compute the resulting coordinate-space gradient as
\begin{equation}
    H_t^{(0)}
    =
    U^\top
    \nabla_{\widetilde{W}_t}
    \mathcal L_t^{\mathrm{sel}}
    V
    \big|_{\widetilde{W}_t=W_{t-1}} .
    \label{eq:initial_coordinate_gradient}
\end{equation}
For each candidate pair $(i,j)$, we then define
\begin{equation}
    q_{t,ij}
    =
    \bigl\langle
        H_t^{(0)},
        B^L_{ij}(\boldsymbol d_{t-1})
    \bigr\rangle_F^2
    +
    \bigl\langle
        H_t^{(0)},
        B^R_{ij}(\boldsymbol d_{t-1})
    \bigr\rangle_F^2 .
    \label{eq:pair_score}
\end{equation}
The top-$\kappa$ pairs form the fixed support $\mathcal P_t$. Their coefficients are subsequently initialized to zero and optimized during the session.

\paragraph{Coordinate-space update.}

For compactness, we denote the complete session-local update in the fixed coordinate system by
\begin{equation}
    \Delta C_t
    :=
    \Delta D_t+\Gamma_t,
    \qquad
    \Delta W_t
    :=
    U\Delta C_tV^\top .
    \label{eq:effective_weight}
\end{equation}
With this notation, Eq.~\eqref{eq:space_overview} becomes $\widetilde{W}_t=W_{t-1}+\Delta W_t$.

\subsection{Session Training and Checkpoint Update}
\label{sec:session_training}

Restoring the module index $\nu\in\mathcal{A}$, let $\Phi_t=\{\boldsymbol{\lambda}_{\nu,t}, \boldsymbol{\alpha}_{\nu,t},\boldsymbol{\beta}_{\nu,t}\}_{\nu\in\mathcal{A}}$ collect the session-local parameters, where $\boldsymbol{\alpha}_{\nu,t}$ and $\boldsymbol{\beta}_{\nu,t}$ contain only the coefficients indexed by $\mathcal P_{\nu,t}$. We expand the classifier as $\psi_t=[\psi_{t-1};\psi_t^{\mathrm{new}}]$, freeze $\Theta_{t-1}$ and $\psi_{t-1}$, and optimize only $\Phi_t$ and $\psi_t^{\mathrm{new}}$:
\begin{equation}
    \min_{\Phi_t,\psi_t^{\mathrm{new}}}
    \frac{1}{|\mathcal{D}_t|}
    \sum_{(x,y)\in\mathcal{D}_t}
    \mathcal{L}_{\text{CE}}\left(h_{\psi_t}\left(f_{\Theta_{t-1}, \Phi_t}(x)\right), y\right).
    \label{eq:training_objective}
\end{equation}
For each adapted module, $f_{\Theta_{t-1},\Phi_t}$ uses $\widetilde{W}_{\nu,t} = W_{\nu,t-1}+\Delta W_{\nu,t}$ from Eq.~\eqref{eq:space_overview}, while all other backbone weights remain fixed. After optimization, we merge the learned update as $W_{\nu,t}=W_{\nu,t-1}+\Delta W_{\nu,t}^{\star}$. Together with the expanded classifier $\psi_t$, the updated backbone $\Theta_t$ forms the next checkpoint $\theta_t=(\Theta_t,\psi_t)$. We then discard all session-local parameters, pair supports, and optimizer state, so that $\theta_t=\operatorname{Upd}(\theta_{t-1},\mathcal D_t;\xi_0)$ while maintaining $s_t=\varnothing$. Algorithm~\ref{alg:structured_tangent} summarizes this procedure.

\begin{algorithm}[t]
    \caption{Session-wise training and checkpoint update of \methodname{}}
    \label{alg:structured_tangent}
    \begin{algorithmic}[1]
        \REQUIRE Current checkpoint
        $\theta_{t-1}=(\Theta_{t-1},\psi_{t-1})$,
        fixed side information $\xi_0$ containing
        $\{U_\nu,V_\nu\}_{\nu\in\mathcal A}$,
        data $\mathcal D_t$, pair budget $\kappa$
        \STATE Expand the classifier and initialize
        $\psi_t^{\mathrm{new}}$
        \FOR{each $\nu\in\mathcal{A}$}
            \STATE Compute $\boldsymbol{d}_{\nu,t-1}$ by
            Eq.~\eqref{eq:current_coordinates} and initialize
            $\boldsymbol{\lambda}_{\nu,t}$ to zero
        \ENDFOR
        \STATE At the zero-update point, compute
        $\{H_{\nu,t}^{(0)}\}_{\nu\in\mathcal A}$ using one backward pass
        on a small selection batch $\mathcal B_t^{\mathrm{sel}}\subseteq\mathcal D_t$
        \FOR{each $\nu\in\mathcal{A}$}
            \STATE Select $\mathcal{P}_{\nu,t}$ using
            Eq.~\eqref{eq:pair_score}
            \STATE Initialize $\boldsymbol{\alpha}_{\nu,t}$ and
            $\boldsymbol{\beta}_{\nu,t}$ to zero
        \ENDFOR
        \STATE Optimize only $\Phi_t=\{\boldsymbol{\lambda}_{\nu,t},
\boldsymbol{\alpha}_{\nu,t},\boldsymbol{\beta}_{\nu,t}\}_{\nu\in\mathcal{A}}$ and $\psi_t^{\mathrm{new}}$ by
        backpropagating Eq.~\eqref{eq:training_objective} through
        Eqs.~\eqref{eq:modulated_spectrum}--\eqref{eq:effective_weight}
        \FOR{each $\nu\in\mathcal{A}$}
            \STATE Set
            $W_{\nu,t}\leftarrow
            W_{\nu,t-1}+\Delta W_{\nu,t}^{\star}$
        \ENDFOR
        \STATE Set $\psi_t\leftarrow[\psi_{t-1};\psi_t^{\mathrm{new}}]$
        \STATE Discard $\Phi_t$,
        $\{\mathcal{P}_{\nu,t}\}_{\nu\in\mathcal{A}}$,
        and the optimizer state
        \RETURN Updated checkpoint $\theta_t=(\Theta_t,\psi_t)$
    \end{algorithmic}
\end{algorithm}

 \begin{table*}[t]
\centering
\begingroup

\setlength{\tabcolsep}{1.8pt}
\renewcommand{\arraystretch}{1.10}

\newcommand{\mres}[2]{\mbox{{\fontsize{10.6}{10.6}\selectfont #1}{\fontsize{8.8}{8.8}\selectfont $\pm$#2}}}

\newcommand{\mainhead}[1]{{\fontsize{11.2}{11.2}\selectfont #1}}
\newcommand{\subhead}[1]{{\fontsize{10.5}{10.5}\selectfont #1}}
\newcommand{\grouphead}[1]{{\fontsize{10.4}{10.4}\selectfont\itshape #1}}

\resizebox{\textwidth}{!}{
\begin{tabular}{@{}lc cc cc cc cc@{}}
\toprule
\multirow{2}{*}{\mainhead{Method}}
& \multirow{2}{*}{\mainhead{\shortstack{$s_{10}$ size\\(M scalars)}}}
& \multicolumn{2}{c}{\mainhead{CIFAR-100 ($10{\times}10$)}}
& \multicolumn{2}{c}{\mainhead{DomainNet ($5{\times}69$)}}
& \multicolumn{2}{c}{\mainhead{ImageNet-R ($10{\times}20$)}}
& \multicolumn{2}{c}{\mainhead{ImageNet-A ($10{\times}20$)}} \\

\cmidrule(lr){3-4}
\cmidrule(lr){5-6}
\cmidrule(lr){7-8}
\cmidrule(lr){9-10}

&
& \subhead{$\bar{A}\!\uparrow$} & \subhead{$A_T\!\uparrow$}
& \subhead{$\bar{A}\!\uparrow$} & \subhead{$A_T\!\uparrow$}
& \subhead{$\bar{A}\!\uparrow$} & \subhead{$A_T\!\uparrow$}
& \subhead{$\bar{A}\!\uparrow$} & \subhead{$A_T\!\uparrow$} \\
\midrule

\multicolumn{10}{l}{\grouphead{Methods retaining auxiliary task-induced state}
} \\

L2P (CVPR 2022)
& $\sim0.08$
& \mres{87.69}{0.05}
& \mres{83.18}{1.20}
& \mres{75.83}{0.98}
& \mres{70.26}{0.25}
& \mres{76.13}{0.46}
& \mres{71.26}{0.44}
& \mres{51.40}{1.95}
& \mres{42.94}{1.27} \\

DualPrompt (ECCV 2022)
& $\sim0.25$
& \mres{86.41}{0.66}
& \mres{81.48}{0.86}
& \mres{73.84}{0.45}
& \mres{68.26}{0.90}
& \mres{73.81}{0.39}
& \mres{68.22}{0.20}
& \mres{54.68}{1.24}
& \mres{45.49}{0.96} \\

CODA-Prompt (CVPR 2023)
& $\sim3.84$
& \mres{90.67}{0.22}
& \mres{86.31}{0.12}
& \mres{76.68}{0.44}
& \mres{70.58}{0.53}
& \mres{78.14}{0.39}
& \mres{\underline{74.05}}{0.41}
& \mres{57.03}{0.94}
& \mres{45.36}{0.78} \\

InfLoRA (CVPR 2024)
& $\sim3.54$
& \mres{\underline{91.33}}{0.48}
& \mres{86.34}{0.76}
& \mres{\underline{77.75}}{0.03}
& \mres{71.01}{0.05}
& \mres{\textbf{80.31}}{0.60}
& \mres{\textbf{74.41}}{0.63}
& \mres{64.36}{1.01}
& \mres{50.75}{1.33} \\

SD-LoRA (ICLR 2025)
& $\sim3.69$
& \mres{90.96}{0.30}
& \mres{\underline{86.77}}{0.30}
& \mres{77.70}{0.07}
& \mres{\underline{71.27}}{0.14}
& \mres{\underline{79.80}}{0.15}
& \mres{72.93}{2.76}
& \mres{\underline{66.10}}{0.54}
& \mres{\underline{55.23}}{0.94} \\

EWC-LoRA (ICLR 2026)
& $\sim14.16$
& \mres{\textbf{92.25}}{0.17}
& \mres{\textbf{87.83}}{0.18}
& \mres{\textbf{79.08}}{0.15}
& \mres{\textbf{72.94}}{0.21}
& \mres{78.21}{0.65}
& \mres{72.58}{0.58}
& \mres{\textbf{66.33}}{0.37}
& \mres{\textbf{55.71}}{0.60} \\

\midrule

\multicolumn{10}{l}{\grouphead{Task-state-free methods ($s_t=\varnothing$)}
} \\

Finetuning
& 0
& \mres{88.17}{0.45}
& \mres{79.09}{1.53}
& \mres{75.12}{0.12}
& \mres{65.57}{0.20}
& \mres{73.18}{0.32}
& \mres{60.42}{1.64}
& \mres{54.55}{1.44}
& \mres{32.85}{1.53} \\

Seq-LoRA
& 0
& \mres{89.74}{0.58}
& \mres{82.99}{0.84}
& \mres{\underline{77.44}}{0.08}
& \mres{\underline{69.79}}{0.11}
& \mres{75.57}{0.23}
& \mres{64.87}{0.73}
& \mres{58.28}{0.85}
& \mres{40.01}{1.32} \\

BiLoRA (CVPR 2025)
& 0
& \mres{\underline{90.62}}{0.42}
& \mres{\underline{85.99}}{0.49}
& \mres{73.86}{0.21}
& \mres{69.75}{0.23}
& \mres{\underline{77.38}}{0.88}
& \mres{\textbf{74.28}}{0.92}
& \mres{\underline{62.82}}{0.65}
& \mres{\underline{51.05}}{0.74} \\

\rowcolor{gray!12}
SPACE (Ours)
& 0
& \mres{\textbf{91.54}}{0.19}
& \mres{\textbf{87.20}}{0.36}
& \mres{\textbf{77.87}}{0.10}
& \mres{\textbf{71.67}}{0.15}
& \mres{\textbf{77.77}}{0.48}
& \mres{\underline{73.09}}{0.49}
& \mres{\textbf{67.05}}{0.79}
& \mres{\textbf{56.05}}{0.95} \\

\bottomrule
\end{tabular}
}

\endgroup

\caption{Main CIL results reported as mean $\pm$ standard deviation. Here, the $s_{10}$ column reports auxiliary task-induced state after a standardized 10-session sequence. It is therefore independent of the 5-session DomainNet protocol. Best and second-best results within each method group are shown in bold and underline.}

\label{tab:main_results}
\end{table*}

\section{Experiments}

\subsection{Experimental Setup}

\textbf{Benchmarks.} We evaluate our method on four CIL benchmarks with pre-trained Vision Transformers, spanning standard object recognition, cross-domain variation, and challenging distribution shifts: CIFAR-100~\cite{krizhevsky2009cifar}, DomainNet~\cite{peng2019domainnet}, ImageNet-R~\cite{hendrycks2021imagenetr}, and ImageNet-A~\cite{hendrycks2021imageneta}. CIFAR-100 is split into 10 tasks with 10 classes per task. ImageNet-R and ImageNet-A each contain 200 classes and are split into 10 tasks with 20 classes per task. DomainNet contains 345 classes from six visual domains and is split into 5 tasks with 69 classes per task. During evaluation, task identities are not provided.

\textbf{Metrics.} Let $A_{t,i}$ denote the accuracy on task $i$ after session $t$, and let $A_t=\frac{1}{t}\sum_{i=1}^{t}A_{t,i}$ denote the accuracy averaged over all tasks observed up to that point. We report the average incremental accuracy $\bar{A}=\frac{1}{T}\sum_{t=1}^{T}A_t$ and the final accuracy $A_T=\frac{1}{T}\sum_{i=1}^{T}A_{T,i}$. Unless otherwise stated, results are reported as mean $\pm$ standard deviation over five runs using seeds $\{0,1,2,3,4\}$.

\textbf{Baselines.} We restrict comparisons to rehearsal-free PTM-based CIL methods that use the same classifier protocol and confine continual adaptation to the backbone. These include prompt-based L2P, DualPrompt, and CODA-Prompt~\cite{l2p,dualprompt,codaprompt}, and low-rank InfLoRA, SD-LoRA, BiLoRA, and EWC-LoRA~\cite{inflora,sdlora,bilora,ewclora}. We exclude methods that store class prototypes or modify the classifier architecture or its training procedure, since their gains cannot be attributed solely to backbone adaptation under matched classifier logic. Sequential K/V Finetuning and sequential LoRA (Seq-LoRA) serve as lower-bound baselines. Besides accuracy, we report the size of auxiliary task-induced state retained after 10 sessions to assess compliance with the task-state-free constraint.

\textbf{Implementation details.} All methods use a ViT-B/16~\cite{dosovitskiy2021vit} backbone pretrained on ImageNet-21K~\cite{deng2009imagenet}. For our method, we instantiate the adapted-module set $\mathcal A$ with the key and value projection matrices in all Transformer blocks. Pair selection uses a gradient estimate from only 32 samples, with the pair budget fixed to $\kappa=64$. For competing methods, we follow the reproduction settings reported in EWC-LoRA~\cite{ewclora}, except for BiLoRA, for which we use the configuration from its original paper~\cite{bilora}. Regardless of the configuration source, all methods use a batch size of 128 and the same number of training epochs within each dataset.  We use Adam~\cite{kingma2015adam} with a cosine learning-rate schedule. Full training configurations and implementation details are provided in the Appendix.

\begin{table}[t]
\centering
\footnotesize
\setlength{\tabcolsep}{2.2pt}
\renewcommand{\arraystretch}{1.08}
\begin{tabular}{@{}lcccc@{}}
\toprule
& \multicolumn{2}{c}{CIFAR100 ($20{\times}5$)}
& \multicolumn{2}{c}{ImageNet-R ($20{\times}10$)} \\
\cmidrule(lr){2-3}\cmidrule(l){4-5}
Method
& $\bar{A}\uparrow$ & $A_T\uparrow$
& $\bar{A}\uparrow$ & $A_T\uparrow$ \\
\midrule
Finetuning
& $\meanstd{45.84}{0.58}$ & $\meanstd{23.04}{0.23}$
& $\meanstd{38.31}{0.73}$ & $\meanstd{16.41}{0.78}$ \\

Seq-LoRA
& $\meanstd{87.01}{0.14}$ & $\meanstd{72.68}{0.65}$
& $\meanstd{56.42}{0.10}$ & $\meanstd{23.97}{2.45}$ \\

SD-LoRA
& $\meanstd{90.30}{0.18}$ & \textbf{85.69}{\scriptsize $\pm$0.31}
& \underline{74.41}{\scriptsize $\pm$0.24} & $\meanstd{67.68}{0.79}$ \\

InfLoRA
& $\meanstd{88.18}{0.84}$ & $\meanstd{81.39}{0.71}$
& \textbf{77.16}{\scriptsize $\pm$0.40}
& \textbf{70.90}{\scriptsize $\pm$0.54} \\

BiLoRA
& $\meanstd{87.81}{0.41}$ & $\meanstd{81.31}{0.65}$
& $\meanstd{66.59}{0.28}$ & $\meanstd{60.71}{0.14}$ \\

EWC-LoRA
& \textbf{90.37}{\scriptsize $\pm$0.04} & $\meanstd{84.79}{0.87}$
& $\meanstd{73.65}{0.12}$ & $\meanstd{66.90}{0.09}$ \\
\midrule
SPACE (Ours)
& \underline{89.84}{\scriptsize $\pm$0.35}
& \underline{85.15}{\scriptsize $\pm$0.39}
& 74.11{\scriptsize $\pm$0.09}
& \underline{67.84}{\scriptsize $\pm$0.90} \\
\bottomrule
\end{tabular}

\caption{
Long-horizon CIL results on 20-task splits of CIFAR-100 ($20{\times}5$) and ImageNet-R ($20{\times}10$). SPACE retains no auxiliary task-induced state beyond its evolving checkpoint, so these longer sequences evaluate stability under accumulated updates. Best and second-best results are shown in bold and underlined, respectively.
}
\label{tab:long_horizon}
\end{table}

\begin{figure}[t]
    \centering
    \includegraphics[width=\columnwidth]{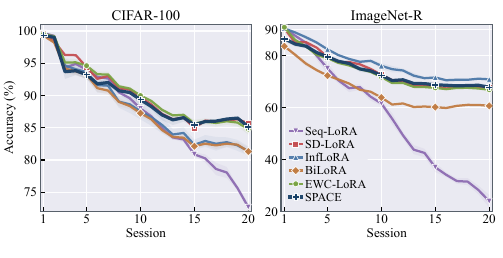}
    \caption{
    $A_t$ curves on two 20-task sequences. The curves examine whether task-state-free adaptation remains stable as the number of sessions increases.
    }
    \label{fig:long_horizon_curves}
\end{figure}

\subsection{Main Results under the Task-State-Free Constraint}

We first examine whether continual learning can remain competitive without retaining auxiliary task-induced state across sessions. Table~\ref{tab:main_results} compares representative methods retaining auxiliary task-induced state with task-state-free methods on four class-incremental benchmarks. Here, $s_{10}$ measures the auxiliary task-induced parameters retained after 10 sessions. Among task-state-free methods, our method achieves the highest average incremental accuracy on all four benchmarks and the highest final accuracy on three of them, while ranking second on ImageNet-R. It consistently improves over Finetuning and Seq-LoRA, and also outperforms BiLoRA on most metrics. Despite retaining no auxiliary prompts, projection subspaces or  importance estimates, it remains competitive with approaches that retain auxiliary task-induced state and obtains the best overall results on ImageNet-A. 

\paragraph{Long-horizon stability under task-state-free adaptation.}
We further test whether a single evolving model state remains effective over longer task sequences. We split CIFAR-100 and ImageNet-R into 20 tasks and report the aggregate results in Table~\ref{tab:long_horizon} and the per-session trajectories in Figure~\ref{fig:long_horizon_curves}. With fewer trainable degrees of freedom, \methodname{} shows slightly weaker plasticity in the early sessions. This constraint, however, also limits model drift as updates accumulate. \methodname{} therefore retains strong average and final accuracy and substantially outperforms Finetuning and Seq-LoRA, whose final accuracy deteriorates over time. It also remains competitive with methods that retain auxiliary task-induced states. Additional results on 50-task sequences and with a larger ViT-L/16 backbone are provided in the appendix of the extended version.

\begin{table}[t]
\centering
\setlength{\tabcolsep}{4.2pt}
\renewcommand{\arraystretch}{1.05}
\small
\begin{tabular}{l|ccc}
\toprule
\multicolumn{1}{c|}{Method}
& \makecell{\# Trainable Params.\\w/ head $\downarrow$}
& \makecell{Time / task\\(min) $\downarrow$}
& \makecell{Peak memory\\(GB) $\downarrow$}
\\
\midrule
Seq-LoRA
& 376,330 & $\meanstd{8.33}{0.08}$ & $13.15$
\\
SD-LoRA
& 376,351 & $\sim\meanstd{9.18}{0.03}$ & $\sim30.43$
\\
BiLoRA
& \underline{79,690} & \underline{7.66}{\scriptsize $\pm$0.04} & $\textbf{13.07}$
\\
InfLoRA
& 192,010 & $\meanstd{7.88}{0.12}$ & $\underline{13.14}$
\\
EWC-LoRA
& 376,330 & $\meanstd{8.66}{0.08}$ & $13.52$
\\
SPACE (Ours)
& \textbf{29,194} & \textbf{6.12}{\scriptsize $\pm$0.01} & $13.19$
\\
\bottomrule
\end{tabular}
\caption{Training efficiency on CIFAR-100 with 10 tasks, measured on an RTX 4090 server with a batch size of 128. All methods use the same backbone, precision, and hardware configuration. Trainable parameters include the classifier head, and time is averaged per task (SD-LoRA estimated via gradient accumulation).}
\label{tab:training_efficiency}
\end{table}

\paragraph{Training efficiency.}
Table~\ref{tab:training_efficiency} compares training cost under aligned settings. Consistent with its compact per-module parameterization of $r$ diagonal log-scales and two tangent coefficients for each of $\kappa$ selected pairs, our method reduces the number of trainable parameters by $2.7{\times}$--$12.9{\times}$ relative to the baselines while achieving the lowest per-task training time. Its peak memory also remains comparable to the most memory-efficient methods.

\begin{table*}[t!]
\centering
\resizebox{\textwidth}{!}{
\begin{tabular}{lccc cc cc cc}
\toprule
\multirow{2}{*}{Variant}
& \multirow{2}{*}{Diag.}
& \multirow{2}{*}{Pairs}
& \multirow{2}{*}{Guided}
& \multicolumn{2}{c}{CIFAR-100}
& \multicolumn{2}{c}{ImageNet-R}
& \multicolumn{2}{c}{ImageNet-A} \\
\cmidrule(lr){5-6}
\cmidrule(lr){7-8}
\cmidrule(lr){9-10}
& & &
& $\bar{A}\!\uparrow$ & $A_T\!\uparrow$
& $\bar{A}\!\uparrow$ & $A_T\!\uparrow$
& $\bar{A}\!\uparrow$ & $A_T\!\uparrow$ \\
\midrule

Finetuning
& \xmark & \xmark & \xmark
& $\meanstd{88.17}{0.45}$ & $\meanstd{79.09}{1.53}$
& $\meanstd{73.18}{0.32}$ & $\meanstd{60.42}{1.64}$
& $\meanstd{54.55}{1.44}$ & $\meanstd{32.85}{1.53}$ \\

Tangent pairs only
& \xmark & \cmark & \cmark
& $\meanstd{91.19}{0.14}$ & $\meanstd{86.56}{0.27}$
& $\meanstd{75.75}{0.46}$ & $\meanstd{71.64}{0.64}$
& $\meanstd{61.25}{0.69}$ & $\meanstd{51.90}{0.48}$ \\

Diagonal only
& \cmark & \xmark & \xmark
& $\meanstd{91.35}{0.04}$ & $\meanstd{86.94}{0.36}$
& $\meanstd{76.93}{0.17}$ & $\meanstd{72.70}{0.24}$
& $\meanstd{66.18}{0.36}$ & $\meanstd{55.56}{0.58}$ \\

\hspace{1.2em}$+$ Random pairs
& \cmark & \cmark & \xmark
& $\bestmeanstd{91.66}{0.30}$ & $\bestmeanstd{87.22}{0.36}$
& $\meanstd{77.22}{0.23}$ & $\meanstd{72.94}{0.25}$
& $\meanstd{66.84}{0.58}$ & $\meanstd{55.95}{0.71}$ \\

\midrule

SPACE (Ours)
& \cmark & \cmark & \cmark
& $\meanstd{91.54}{0.19}$ & $\meanstd{87.20}{0.36}$
& $\bestmeanstd{77.77}{0.48}$ & $\bestmeanstd{73.09}{0.49}$
& $\bestmeanstd{67.05}{0.79}$ & $\bestmeanstd{56.05}{0.95}$ \\

\bottomrule
\end{tabular}
}
\caption{
Ablation study of \methodname{} on CIFAR-100, ImageNet-R, and ImageNet-A. We report average incremental accuracy $\bar{A}$ and final accuracy $A_T$ as mean $\pm$ standard deviation over five runs. ``Diag.'' applies multiplicative modulation to the diagonal core coefficients, ``Pairs'' adds 64 structured tangent pairs per adapted module, and ``Guided'' indicates gradient-based pair selection. The Random pairs variant uses the same pair budget without gradient guidance. The best result in each column is in bold.
}
\label{tab:ablation}
\end{table*}

\subsection{Ablation and Sensitivity Analysis}

Table~\ref{tab:ablation} examines the diagonal modulation, structured tangent pairs, and gradient-guided pair selection. Both diagonal and off-diagonal update components improve $A_T$ on all three benchmarks. Compared with finetuning, tangent pairs yield gains of 7.47/11.22/19.05 pp on CIFAR-100, ImageNet-R, and ImageNet-A, while diagonal modulation yields gains of 7.85/12.28/22.71 pp. Compared with tangent pairs alone, diagonal modulation further improves $A_T$ by 0.38, 1.06, and 3.66 pp on the three benchmarks, showing that diagonal modulation provides the main update. Adding guided pairs to the diagonal-only variant further improves $\bar{A}/A_T$ by 0.19/0.26, 0.84/0.39, and 0.87/0.49 pp. Random and guided selection perform similarly on CIFAR-100, while guidance improves $\bar{A}/A_T$ over random selection by 0.55/0.15 pp on ImageNet-R and 0.21/0.10 pp on ImageNet-A. These results suggest that guided cross-coordinate coupling is more helpful under challenging distribution shifts.

\begin{figure}[t]
    \centering
    \includegraphics[width=\columnwidth]{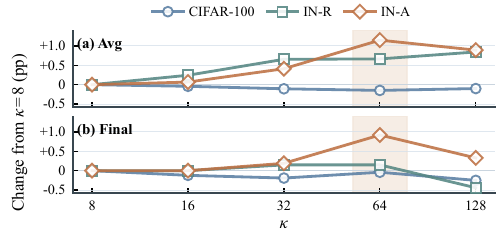}
    \caption{
    Sensitivity to the per-module pair budget $\kappa$. Changes are measured relative to $\kappa=8$ on three 10-session benchmarks (IN-R for ImageNet-R, IN-A for ImageNet-A).
    }
    \label{fig:pair_budget}
\end{figure}

Figure~\ref{fig:pair_budget} studies the number of structured pairs allocated to each projection. Performance is relatively insensitive to the precise budget on CIFAR-100, while ImageNet-R and ImageNet-A benefit more clearly from increasing \(\kappa\) up to 64. Using \(\kappa=128\) provides no consistent additional gain and can reduce final accuracy, indicating that simply increasing the off-diagonal pair budget does not guarantee better performance. We therefore use $\kappa = 64$ by default, balancing accuracy, stability, and parameter efficiency across the four benchmarks.

\subsection{What governs stability and plasticity in \emph{task-state-free} adaptation?}

Without auxiliary task state, the evolving checkpoint must retain prior knowledge while adapting to new classes. We isolate two factors: the update coordinate system and the update structure within it.
\begin{figure}[t]
    \centering
    \includegraphics[width=\columnwidth]{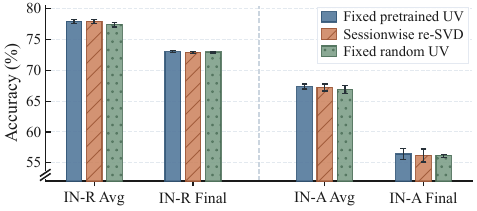}
    \caption{
    Comparison of fixed pretrained, sessionwise re-SVD, and fixed random coordinate bases on ImageNet-R (IN-R) and ImageNet-A (IN-A).
    }
    \label{fig:uv_basis}
\end{figure}

\paragraph{Coordinate choice has limited influence.}
We first keep the diagonal--tangent update unchanged and vary only the coordinates, comparing fixed pretrained bases, session-wise re-SVD, and fixed random orthogonal coordinate bases. As shown in Fig.~\ref{fig:uv_basis}, these choices produce only modest differences in average and final accuracy on ImageNet-R and ImageNet-A. The exact basis and whether it is recomputed across sessions are therefore not dominant performance factors. We use pretrained SVD bases as a task-independent default. With any of these bases, we meet the task-state-free constraint by merging each session update into the checkpoint and discarding session-local variables.

\begin{figure}[t!]
\centering
\includegraphics[width=\columnwidth]{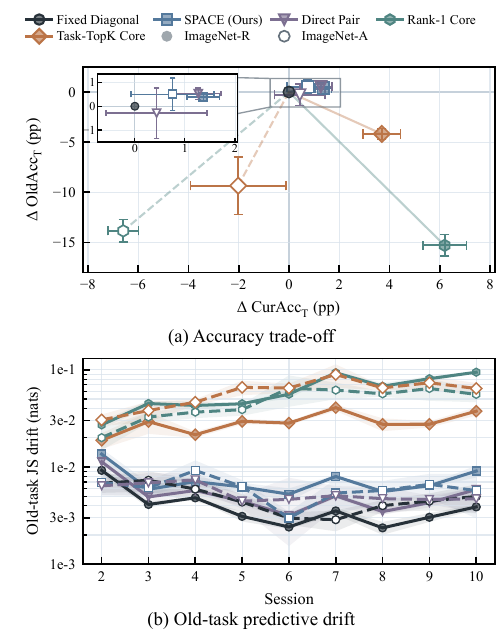}
\caption{
Effects of core-update parameterization under pretrained-SVD coordinates.
Error bars show $\pm$ one standard deviation over seeds $\{0,1,2\}$. (b) Old-task JS drift induced by each update for $t>1$ (log scale, lower is better).
}
\label{fig:mechanism}
\end{figure}

\paragraph{Core-update parameterization shapes the trade-off.}
Using a fixed pretrained-SVD coordinate basis, we vary only the parameterization of the update core in the resulting projected space and match parameter budgets across variants. Fixed Diagonal updates only diagonal core entries and serves as the reference.  Task-TopK updates the top \(K=64 \times 2 +768\) core entries ranked by gradient magnitude. Rank-1 Core applies a rank-one core update. Direct Pair learns the entries of each selected pair without tangent coupling. We report $\mathrm{CurAcc}_T=\frac{1}{T}\sum_{t=1}^{T}A_{t,t}$ and  $\mathrm{OldAcc}_T=\frac{1}{T-1}\sum_{i=1}^{T-1}A_{T,i}$ as measures of current-task learning and final retention. We also report session-wise old-task JS drift~\cite{lin1991divergence} to track how prediction changes on previous tasks evolve across sessions. Lower values indicate greater stability. See the appendix for the full definition.

Figure~\ref{fig:mechanism}(a) plots  \(\Delta\mathrm{CurAcc}_T\) and \(\Delta\mathrm{OldAcc}_T\) relative to Fixed Diagonal. Task-TopK and Rank-1 Core show larger plasticity gains on ImageNet-R, but large retention losses on both benchmarks and an order-of-magnitude higher JS drift than Fixed Diagonal, Direct Pair, and SPACE (Figure~\ref{fig:mechanism}(b)).  Relative to Direct Pair, SPACE improves  $\mathrm{CurAcc}_T$ by 0.1 pp on ImageNet-R and 0.3 pp on ImageNet-A, with comparable or better  $\mathrm{OldAcc}_T$ (Figure~\ref{fig:mechanism}(a)). Overall, Fixed Diagonal and Direct Pair remain stable but adapt less, Task-TopK and Rank-1 Core are more aggressive but unstable, and SPACE improves adaptation while preserving low functional drift.

\section{Conclusion}
We ask whether a single model can sustain continual adaptation without auxiliary task-induced state. We investigate this through SPACE, a compact diagonal-plus-sparse-pair update parameterization that merges each session update into a single evolving checkpoint. Across standard and long-horizon benchmarks, this task-state-free learner remains competitive with strong state-dependent methods while using far fewer trainable parameters. Our analyses show that the coordinate basis has limited influence, whereas update support and coupling shape the stability--plasticity trade-off. In particular, sparse tangent pairs improve new-class adaptation while preserving the low predictive drift of predominantly diagonal updates. More broadly, these results suggest that structured updates enable a single evolving model to carry its own continual adaptation.

\paragraph{Limitations and Future Work.}
Our evaluation is limited to ViT-based image classification. Future work will theoretically analyze how core support and coupling govern this trade-off and extend SPACE to other modalities and non-Transformer architectures.

\clearpage

\section*{Acknowledgements}
This work was supported by the Natural Science Basic Research Program of Shaanxi under Grant 2026JC-YBMS-0809.

\bibliography{aaai2027}

\clearpage

\setcounter{secnumdepth}{3}
\twocolumn[
\begin{center}
    \vspace*{0.5em} 
    {\LARGE\bfseries Task-State-Free Class-Incremental Learning via Structured Core Evolution\par} 
    \vspace{1.2em}
    {\LARGE\bfseries Appendix\par} 
    
    \vspace{2.5em}
\end{center}
]

\setcounter{section}{0}
\setcounter{figure}{0}
\setcounter{table}{0}
\setcounter{equation}{0}
\renewcommand{\theequation}{A.\arabic{equation}}
\renewcommand{\thefigure}{A.\arabic{figure}}
\renewcommand{\thetable}{A.\arabic{table}}

\providecommand{\TODO}[1]{\textcolor{red}{\textbf{[TODO: #1]}}}

\section{Implementation Details}
\label{app:experimental_details}

\subsection{Shared Experimental Settings}

The dataset-level settings for SPACE and the reproduced baselines are summarized in Table~\ref{tab:app_shared_settings}. Unless stated otherwise below, all methods use Adam with cosine learning-rate decay. We use the official training and test split of CIFAR-100 and the benchmark split of DomainNet. For ImageNet-R and ImageNet-A, we use a class-stratified 80/20 split generated with seed 42. All splits are fixed across methods and runs. Classes are presented in dataset-index order without shuffling. The same settings are used for the 10-task and 20-task experiments.
\begin{table}[t]
\centering
\small
\setlength{\tabcolsep}{3pt}
\resizebox{\columnwidth}{!}{
\begin{tabular}{lcccccc}
\toprule
Dataset & Epochs & FC LR & Batch & Optimizer & Scheduler & Classifier \\
\midrule
CIFAR-100 & 20 & $5\times10^{-3}$
& \multirow{4}{*}{128}
& \multirow{4}{*}{Adam}
& \multirow{4}{*}{Cosine}
& \multirow{4}{*}{Linear} \\
DomainNet & 5 & $5\times10^{-3}$ & & & & \\
ImageNet-R & 50 & $5\times10^{-4}$ & & & & \\
ImageNet-A & 10 & $5\times10^{-3}$ & & & & \\
\bottomrule
\end{tabular}}
\caption{Shared dataset-level settings. FC LR denotes the learning rate of the new classifier.}
\label{tab:app_shared_settings}
\end{table}

\paragraph{Adapted modules.}
For SPACE and the reproduced subspace and low-rank methods, we adapt the key and value projections in all 12 Transformer blocks. This gives $N_{kv}=24$ adapted projections for ViT-B/16.

\paragraph{Classifier.}
At task $t$, only the new classifier is trained and all previous classifiers are frozen. At inference, their logits are concatenated to predict over all seen classes. Task identity is not provided. This protocol is used for all reproduced methods.

\paragraph{Incremental session protocol.}
Each session corresponds to one incremental task with known training boundaries. SPACE selects the pair support once at the start of the session. At each mini-batch, we update the session-local coefficients and the classifier head for the new classes. At the end of the session, we merge the learned weight update into the checkpoint and discard all session-local state.

\paragraph{Efficiency measurement.}
\label{app:efficiency}
All efficiency results are measured on a single NVIDIA RTX 4090 with batch size 128. Task time includes pair selection, task training, and evaluation. We report the peak allocated GPU memory during training.

\subsection{Method-Specific Settings}

\paragraph{SPACE.}
Each adapted projection uses $\kappa=64$ tangent pairs, and pair selection uses a gradient estimate from 32 examples. SPACE uses Adam with $(\beta_1,\beta_2)=(0.9,0.999)$. Its learning rates are listed in Table~\ref{tab:app_space_optimization}. The diagonal and pair learning rates are further examined in Section~\ref{app:lr_sensitivity}.

\begin{table}[h]
\centering
\small
\setlength{\tabcolsep}{4pt}
\caption{SPACE-specific optimization settings. Diag.\ LR and pair LR denote the learning rates of the diagonal and tangent-pair coefficients.}
\label{tab:app_space_optimization}
\begin{tabular}{lccc}
\toprule
Dataset & Diag.\ LR & Pair LR\\
\midrule
CIFAR-100 & $1\times10^{-3}$ & $1\times10^{-3}$\\
DomainNet & $5\times10^{-3}$ & $5\times10^{-4}$\\
ImageNet-R & $1\times10^{-3}$ & $5\times10^{-4}$\\
ImageNet-A & $5\times10^{-3}$ & $5\times10^{-4}$\\
\bottomrule
\end{tabular}
\end{table}

\paragraph{Baselines.}

Seq-LoRA, InfLoRA~\cite{inflora}, SD-LoRA~\cite{sdlora}, and EWC-LoRA~\cite{ewclora} use rank 10 on CIFAR-100, ImageNet-R, and ImageNet-A and rank 30 on DomainNet. Following its original setting, we use Adam with $(\beta_1,\beta_2)=(0.9,0.99)$, $\gamma=0.9$, and $\lambda=10^7$. Its LR/FC LR are $5\times10^{-4}/5\times10^{-3}$ on CIFAR-100, DomainNet, and ImageNet-A, and $5\times10^{-4}/5\times10^{-4}$ on ImageNet-R. Weight decay is $5\times10^{-3}$ on ImageNet-R and zero otherwise.

For InfLoRA, the initial threshold is 0.95 on CIFAR-100 and DomainNet and 0.98 on ImageNet-R and ImageNet-A.  In the 20-task experiments, Finetuning, Seq-LoRA, and InfLoRA use LR/FC LR $5\times10^{-4}/5\times10^{-3}$ on CIFAR-100 and $5\times10^{-4}/5\times10^{-4}$ on ImageNet-R, with zero weight decay. For SD-LoRA, LR/FC LR/weight decay are $8\times10^{-3}/8\times10^{-3}/0$ on CIFAR-100 and $0.01/0.01/5\times10^{-4}$ on ImageNet-R. For BiLoRA~\cite{bilora}, we use the configuration reported in the original paper.

For the 10-task comparison, we draw on previously reported baseline results~\citep{ewclora}. EWC-LoRA is reproduced from its official code with five seeds, and SPACE is evaluated with the same number of seeds. All 20-task results are reproduced with three seeds under the shared data split, class order, and classifier protocol.

\section{Theoretical Analysis}
\label{app:analysis}

The diagonal branch limits interference by rescaling coordinates independently. This compact update can have full rank. The tangent branch couples selected spectral directions through the tangents of Givens rotations. Both branches use fixed coordinates, so their updates can be merged into one model after each session. We analyze these updates and relate their sum to changes in the output of an adapted projection.

\paragraph{Setup.}
Following Section ``Shared Coordinates from the Pretrained SVD'', we consider one adapted module and omit its index $\nu$. The fixed bases satisfy $U^\top U=V^\top V=I$. At the beginning of session $t$,
\begin{equation}
C_{t-1}=U^\top W_{t-1}V,
\qquad
\boldsymbol d_{t-1}=\operatorname{diag}(C_{t-1}).
\label{eq:app_core_setup}
\end{equation}
SPACE learns $\Delta C_t=\Delta D_t+\Gamma_t$ and merges it as
\begin{equation}
W_t=W_{t-1}+U\Delta C_tV^\top.
\label{eq:app_merge_setup}
\end{equation}
Here, $\Delta D_t$ rescales the diagonal coefficients and $\Gamma_t$ has zero diagonal and contains the selected tangent-pair updates.

\subsection{Direction Adaptation in the Tangent Branch}

\paragraph{Proposition 1.}
\textit{The left and right tangent bases in SPACE are the zero-angle derivatives of a two-sided Givens rotation. They provide first-order changes between selected spectral directions without changing the diagonal core.}

\medskip

\paragraph{\textit{Proof.}}
Let
\begin{equation}
R_{ij}(\rho)=\exp(\rho\Omega_{ij}),
\qquad
D=\operatorname{Diag}(\boldsymbol d_t).
\label{eq:app_givens_rotation}
\end{equation}
Applying independent Givens rotations on the left and right gives
\begin{equation}
C_{ij}^{\mathrm{rot}}(\alpha,\beta)
=R_{ij}(\alpha)D R_{ij}(\beta)^\top.
\label{eq:app_two_sided_rotation}
\end{equation}
Since $R_{ij}(\rho)=I+\rho\Omega_{ij}+\mathcal O(\rho^2)$, expansion at zero gives
\begin{equation}
\begin{aligned}
C_{ij}^{\mathrm{rot}}(\alpha,\beta)
={}&D+\alpha\Omega_{ij}D-\beta D\Omega_{ij}\\
&+\mathcal O\!\left(
\alpha^2+\beta^2+|\alpha\beta|
\right).
\end{aligned}
\label{eq:app_rotation_expansion}
\end{equation}
The two derivatives at zero are
\begin{equation}
\begin{aligned}
\left.
\frac{\partial C_{ij}^{\mathrm{rot}}}
{\partial\alpha}
\right|_{(0,0)}
&=\Omega_{ij}D
=B^L_{ij}(\boldsymbol d_t),\\
\left.
\frac{\partial C_{ij}^{\mathrm{rot}}}
{\partial\beta}
\right|_{(0,0)}
&=-D\Omega_{ij}
=B^R_{ij}(\boldsymbol d_t).
\end{aligned}
\label{eq:app_rotation_derivatives}
\end{equation}
Both derivatives have zero diagonal and add linearly across selected pairs. Their weighted sum gives $\Gamma_t$ in Eq.~\eqref{eq:pairwise_update}.

\subsection{Task Updates in a Single Merged Core}

\paragraph{Proposition 2.}
\textit{Under the fixed bases $U$ and $V$, the current core contains the sum of all merged SPACE updates. Its accumulated diagonal and tangent components are orthogonal under the Frobenius inner product.}

\medskip

\paragraph{\textit{Proof.}}
Substituting Eq.~\eqref{eq:app_merge_setup} into Eq.~\eqref{eq:app_core_setup} gives
\begin{equation}
\begin{aligned}
C_t
&=U^\top W_tV\\
&=U^\top W_{t-1}V+\Delta C_t\\
&=C_{t-1}+\Delta D_t+\Gamma_t.
\end{aligned}
\label{eq:app_core_recursion}
\end{equation}
Since $\Gamma_t$ has zero diagonal and $\Delta D_t=\operatorname{Diag}(\boldsymbol d_t-\boldsymbol d_{t-1})$,
\begin{equation}
\operatorname{diag}(C_t)
=\boldsymbol d_{t-1}
+(\boldsymbol d_t-\boldsymbol d_{t-1})
=\boldsymbol d_t.
\label{eq:app_recovered_diagonal}
\end{equation}
Starting from $C_0=D_0=\operatorname{Diag}(\boldsymbol d_0)$, where $\boldsymbol d_0=\boldsymbol\sigma_0$, repeated application of Eq.~\eqref{eq:app_core_recursion} yields
\begin{equation}
\begin{aligned}
C_T
&=D_0+\Delta C_{1:T}^{D}
+\Delta C_{1:T}^{\Gamma},\\
\Delta C_{1:T}^{D}
&:=\sum_{t=1}^{T}\Delta D_t
=\operatorname{Diag}(\boldsymbol d_T-\boldsymbol d_0),\\
\Delta C_{1:T}^{\Gamma}
&:=\sum_{t=1}^{T}\Gamma_t.
\end{aligned}
\label{eq:app_accumulated_core}
\end{equation}
The multiplicative recursion also gives
\begin{equation}
\boldsymbol d_T
=\boldsymbol d_0\odot
\exp\!\left(\sum_{t=1}^{T}\boldsymbol\lambda_t\right).
\label{eq:app_accumulated_diagonal}
\end{equation}
The first accumulated component is diagonal and the second has zero diagonal. Hence,
\begin{equation}
\left\langle
\Delta C_{1:T}^{D},
\Delta C_{1:T}^{\Gamma}
\right\rangle_F=0.
\label{eq:app_component_orthogonality}
\end{equation}
The fixed bases preserve the Frobenius norm, so
\begin{equation}
\begin{aligned}
\|W_T-W_0\|_F^2
=\|\Delta C_{1:T}^{D}\|_F^2
+\|\Delta C_{1:T}^{\Gamma}\|_F^2.
\end{aligned}
\label{eq:app_accumulated_weight_norm}
\end{equation}
Thus, the merged core $C_T$ contains all historical changes. The accumulated diagonal and tangent contributions can be measured separately through their Frobenius norms. After session $T$, these changes are contained in the current weight $W_T$, and no task-specific SPACE branch is required.

\subsection{Output Change under Gaussian Activations}
Figure~\ref{fig:mechanism}(b) measures the change in old-task predictions after learning a new task. We next study how the accumulated SPACE update affects the output of an adapted projection.

\paragraph{Proposition 3.}
\textit{For a centered Gaussian input activation, the expected squared output change is bounded by the Frobenius norms of the accumulated diagonal and tangent components.}

\medskip

\paragraph{\textit{Proof.}}
Let the input activation of an adapted module satisfy $a\sim\mathcal N(0,\Sigma_a)$. Define
\begin{equation}
\begin{aligned}
\Delta W_{1:T}
&:=W_T-W_0\\
&=U\left(
\Delta C_{1:T}^{D}
+\Delta C_{1:T}^{\Gamma}
\right)V^\top.
\end{aligned}
\label{eq:app_total_weight_change}
\end{equation}
The induced output change $\Delta z_{1:T}=\Delta W_{1:T}a$ follows
\begin{equation}
\Delta z_{1:T}
\sim\mathcal N\!\left(
0,\Delta W_{1:T}\Sigma_a\Delta W_{1:T}^\top
\right).
\label{eq:app_output_distribution}
\end{equation}
Let $\widetilde\Sigma_a=V^\top\Sigma_aV$. Then
\begin{equation}
\begin{aligned}
\mathbb E\|\Delta z_{1:T}\|_2^2
=\operatorname{tr}\!\Big[
&\bigl(\Delta C_{1:T}^{D}
+\Delta C_{1:T}^{\Gamma}\bigr)
\widetilde\Sigma_a\\
&\bigl(\Delta C_{1:T}^{D}
+\Delta C_{1:T}^{\Gamma}\bigr)^\top
\Big].
\end{aligned}
\label{eq:app_expected_output_norm}
\end{equation}
Since $\widetilde\Sigma_a$ is positive semidefinite and $\|\widetilde\Sigma_a\|_2\leq\|\Sigma_a\|_2$, we obtain
\begin{equation}
\begin{aligned}
\mathbb E\|\Delta z_{1:T}\|_2^2
\leq \|\Sigma_a\|_2
\Big(
\|\Delta C_{1:T}^{D}\|_F^2
+\|\Delta C_{1:T}^{\Gamma}\|_F^2
\Big).
\end{aligned}
\label{eq:app_output_norm_bound}
\end{equation}
For isotropic activations with $\Sigma_a=\sigma_a^2I$, equality holds:
\begin{equation}
\begin{aligned}
\mathbb E\|\Delta z_{1:T}\|_2^2
=\sigma_a^2
\Big(
\|\Delta C_{1:T}^{D}\|_F^2
+\|\Delta C_{1:T}^{\Gamma}\|_F^2
\Big).
\end{aligned}
\label{eq:app_isotropic_output_norm}
\end{equation}
Under these assumptions, the two component norms bound the expected squared change in the output of an adapted projection. Figure~\ref{fig:mechanism}(b) examines stability at the level of model predictions.
\section{Learning-Rate Sensitivity}
\label{app:lr_sensitivity}

\begin{figure*}[t]
\centering
\includegraphics[width=0.32\textwidth]{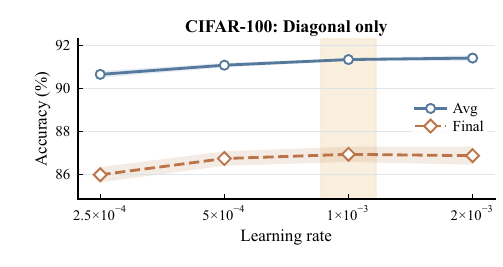}
\includegraphics[width=0.32\textwidth]{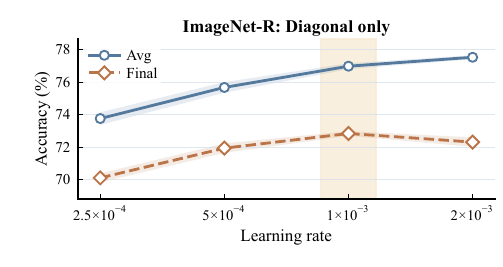}
\includegraphics[width=0.32\textwidth]{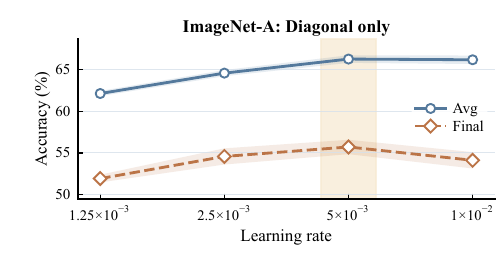}

\vspace{2pt}

\includegraphics[width=0.32\textwidth]{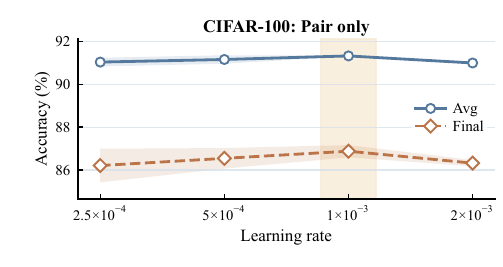}
\includegraphics[width=0.32\textwidth]{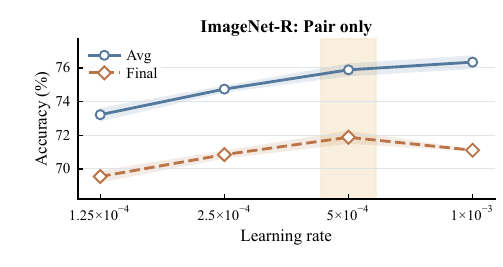}
\includegraphics[width=0.32\textwidth]{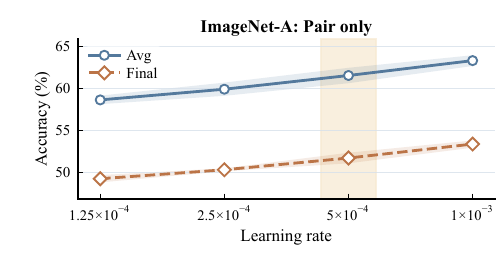}
\caption{Learning-rate sensitivity of the diagonal-only variants (top) and tangent-pair-only variants (bottom). Avg and Final denote $\bar{A}$ and $A_T$, respectively. Curves and bands show the mean and standard deviation over three seeds. The shaded region marks the learning rate used by SPACE for each dataset and component.}
\label{fig:app_lr_sensitivity}
\end{figure*}

We vary the diagonal learning rate in the diagonal-only variant and the pair learning rate in the tangent-pair-only variant. All other settings remain fixed. Figure~\ref{fig:app_lr_sensitivity} reports the mean and standard deviation over three seeds.

\graphicspath{{figures/}{upload/}}

The average incremental accuracy generally increases up to the selected learning-rate region and changes smoothly over the tested range. Final accuracy is less monotonic. It improves at moderate learning rates but can decrease when the update becomes larger. Average incremental accuracy benefits from stronger adaptation during the intermediate sessions, while final accuracy also reflects the accumulated change at the end of the sequence. The selected learning rates provide a consistent balance across the three datasets.

\section{Auxiliary State and Trainable Parameters}
\label{app:state_accounting}

\paragraph{Counting protocol.}
We report the number of floating-point scalars that depend on the observed task sequence and must be retained for later training or inference. The current backbone and classifiers are excluded, as are optimizer states, temporary tensors, and quantities fixed before the task sequence. Under this convention, $s_t=0$ means that the learner retains no auxiliary sequence-dependent state. An additive update that can be losslessly absorbed into the current backbone is not counted separately. A decomposition needed by the method in later sessions is counted.

We calculate $s_{10}$ under the shared 10-task configuration used in the main table. These counts are identical on CIFAR-100, ImageNet-R, and ImageNet-A because the current backbone and classifiers are excluded. DomainNet uses a separate 5-task configuration and is not included in this $s_{10}$ comparison. ViT-B/16 has width $d=768$, 12 Transformer blocks, and $N_{kv}=24$ adapted key/value projections. The counts below follow the configurations used for the reported results.

\paragraph{Prompt-based methods.}
L2P~\cite{l2p} retains a pool of $M=10$ prompts of length $L_p=5$ and one $d$-dimensional retrieval key per prompt. The factor of two below accounts for the key and value prefix prompts. DualPrompt~\cite{dualprompt} retains a global prompt of length $L_g=5$ in two layers and $M_e=10$ expert prompts of length $L_e=5$ in three layers, together with one key per expert prompt. Therefore,
\begin{equation}
\begin{aligned}
s_{10}^{\mathrm{L2P}}
 &=2ML_pd+Md \\
 &=2(10)(5)(768)+(10)(768) \\
 &=84{,}480 \simeq 0.08\text{M},\\
s_{10}^{\mathrm{DualPrompt}}
 &=2d\bigl[(L_g)(2)+M_e(L_e)(3)\bigr]+M_ed\\
 &=2(768)\bigl[(5)(2)+(10)(5)(3)\bigr]+(10)(768)\\
 &=253{,}440 \simeq 0.25\text{M},\\
\end{aligned}
\label{eq:app_prompt_state}
\end{equation}

CODA-Prompt~\cite{codaprompt} adds $M_c=10$ prompt components at each task. Each component is used in five layers and contains an eight-token prompt, one key, and one attention vector. With $T=10$ tasks, its state is
\begin{equation}
\begin{aligned}
s_{10}^{\mathrm{CODA\text{-}Prompt}}
 &=T M_c(5)(8+2)d\\
 &=(10)(10)(5)(8+2)(768)\\
 &=3{,}840{,}000 = 3.84\text{M}.
\end{aligned}
\label{eq:app_coda_state}
\end{equation}

\paragraph{Subspace and low-rank methods.}
InfLoRA retains one DualGPM basis for each of the 12 attention blocks. After task 10, each basis is stored using its 384-dimensional retained subspace (or its equivalent complement). Its additive LoRA update can be absorbed into the current key/value weights, while these bases are still needed to construct the next update. Hence,
\begin{equation}
\begin{aligned}
s_{10}^{\mathrm{InfLoRA}}
 &=\sum_{b=1}^{12} d r_b\\
 &=(12)(768)(384)\\
 &=3{,}538{,}944 \simeq 3.54\text{M}.
\end{aligned}
\label{eq:app_inflora_state}
\end{equation}

SD-LoRA keeps a rank-$r=10$ key/value LoRA branch for every task and projection. Each branch contains two factors with $2dr$ parameters. For each key/value projection, EWC-LoRA retains one diagonal Fisher tensor of size $d\times d$ accumulated across tasks. The corresponding counts are
\begin{equation}
\begin{aligned}
s_{10}^{\mathrm{SD\text{-}LoRA}}
 &=T N_{kv}(2dr)\\
 &=(10)(24)(2)(768)(10)\\
 &=3{,}686{,}400 \simeq 3.69\text{M},\\
s_{10}^{\mathrm{EWC\text{-}LoRA}}
 &=N_{kv}d^2=(24)(768)^2\\
 &=14{,}155{,}776 \simeq 14.16\text{M}.
\end{aligned}
\label{eq:app_lora_state}
\end{equation}
The scalar gates used by SD-LoRA do not change the reported value at the $0.01$M precision used in the main table.

\paragraph{Task-state-free methods.}
Finetuning updates the backbone directly. Seq-LoRA and BiLoRA merge each task update into the backbone and discard the low-rank factors. SPACE similarly merges its update and discards the session-local coefficients and pair indices. None of these methods retains an additional sequence-dependent tensor:
\begin{equation}
s_{10}^{\mathrm{FT}}
=s_{10}^{\mathrm{Seq\text{-}LoRA}}
=s_{10}^{\mathrm{BiLoRA}}
=s_{10}^{\mathrm{SPACE}}
=0.
\label{eq:app_zero_state}
\end{equation}

\paragraph{Persistent footprint of task-independent bases.}
The count $s_{10}=0$ excludes task-independent information. During training, we cache the fixed pretrained SVD bases $\{U_\nu, V_\nu\}_{\nu\in\mathcal{A}}$ alongside the evolving checkpoint by default. We can also recompute them from the original pretrained weights. For ViT-B/16 ($N_{kv}=24$, $d=768$), these task-independent bases comprise $2N_{kv}d^2 = 28311552$ scalars (${\sim}28.31\text{M}$, or ${\sim}108$~MiB in FP32). No separate reference checkpoint is required during continual updates, and the bases are unused at inference once updates are merged. The session-wise re-SVD variant in Figure~5 stores no bases between sessions and achieves comparable accuracy. Decomposing the full model adds ${\sim}0.8$~s per session.

\paragraph{Trainable parameters of SPACE.}
Each of the 24 projections has $d+2\kappa$ trainable coefficients. If task $t$ contains $c_t$ new classes, the total number of trainable parameters is
\begin{equation}
P_t
=N_{kv}(d+2\kappa)+c_t(d+1)
=24(768+2\times64)+769c_t.
\label{eq:app_space_trainable}
\end{equation}
This gives 29,194 parameters for a 10-class task, 36,884 parameters for a 20-class task, and 74,565 parameters for a 69-class DomainNet task. Across the datasets where the reproduced low-rank baselines use rank 10, they require $5.4$--$12.9\times$ more trainable parameters than SPACE. On DomainNet, where these baselines use rank 30, this difference increases to $8.1$--$15.5\times$.

\section{Jensen--Shannon Divergence}
\label{app:measurement_details}
\label{app:js_drift}
Figure~\ref{fig:mechanism}(b) uses the Jensen--Shannon (JS) divergence to quantify how each session update changes predictions on previously learned classes. Let $f_{t-1}(x)$ and $f_t(x)$ denote the logits immediately before and after learning task $t$. We restrict both logits to the old classes $\mathcal{Y}_{1:t-1}$ and apply softmax:
\begin{equation}
\begin{aligned}
p^-_t(\cdot\mid x)
&=\operatorname{softmax}
\bigl(f_{t-1}(x)|_{\mathcal{Y}_{1:t-1}}\bigr),
\\
p^+_t(\cdot\mid x)
&=\operatorname{softmax}
\bigl(f_t(x)|_{\mathcal{Y}_{1:t-1}}\bigr).
\end{aligned}
\label{eq:app_old_distribution}
\end{equation}
We use JS divergence to measure the magnitude of the change in predictions. Its symmetry makes the order of the distributions immaterial, and its bounded range helps us compare drift across sessions and methods. KL divergence is directional and can be large when the second distribution assigns very little probability to a class. For distributions $p$ and $q$, the JS divergence is defined as~\cite{lin1991divergence}
\begin{equation}
\begin{aligned}
\operatorname{JS}(p,q)
&=\tfrac{1}{2}\operatorname{KL}(p\Vert m)
 +\tfrac{1}{2}\operatorname{KL}(q\Vert m),\\
m&=\tfrac{1}{2}(p+q).
\end{aligned}
\end{equation}
We use natural logarithms, so $0\leq\operatorname{JS}(p,q)\leq\ln 2$ and the values are reported in nats.

Write $p^\pm_{t,x}=p^\pm_t(\cdot\mid x)$. For each old task $i<t$, we first average over its test examples:
\begin{equation}
d_{t,i}
=\frac{1}{|\mathcal{D}^{\mathrm{test}}_i|}
\sum_{x\in\mathcal{D}^{\mathrm{test}}_i}
\operatorname{JS}\!\left(p^-_{t,x},p^+_{t,x}\right).
\label{eq:app_js_drift}
\end{equation}
The drift for session $t$ is the macro-average over all old tasks:
\begin{equation}
D_t=\frac{1}{t-1}\sum_{i=1}^{t-1}d_{t,i}.
\label{eq:app_session_js_drift}
\end{equation}
Figure~\ref{fig:mechanism}(b) reports $D_t$ for $t=2,\ldots,T$, averaged over seeds.

\section{Additional Experiments and Analysis}

\subsection{Longer Horizons and Larger Backbones}

\paragraph{50-task incremental sequences.}
Table~\ref{tab:app_50task} reports 50-task results on CIFAR-100, ImageNet-R, and ImageNet-A averaged over three seeds. We omit SD-LoRA because of computational constraints. On both metrics, SPACE ranks first on CIFAR-100 and second on ImageNet-R and ImageNet-A. It outperforms BiLoRA and EWC-LoRA in all six comparisons. InfLoRA achieves higher accuracy on ImageNet-R and ImageNet-A. It retains historical subspaces and uses ${\sim}8\times$ as many trainable parameters as SPACE.

\begin{table}[t]
\centering
\small
\setlength{\tabcolsep}{4pt}
\begin{tabular}{lccc}
\toprule
Method & CIFAR-100 & IN-R & IN-A \\
\midrule
Seq-LoRA & 66.9 / 17.9 & 27.0 / 0.7 & 51.0 / 32.5 \\
EWC-LoRA & 81.5 / 72.0 & 54.6 / 45.4 & 48.0 / 36.0 \\
InfLoRA  & 72.1 / 58.8 & 67.6 / 59.5 & 56.9 / 45.0 \\
BiLoRA   & 74.4 / 63.6 & 54.2 / 47.6 & 45.4 / 35.1 \\
SPACE (Ours) & 85.1 / 77.8 & 61.4 / 52.3 & 55.3 / 43.1 \\
\bottomrule
\end{tabular}
\caption{50-task CIL results ($\overline{A}\,/\,A_T$, \%, mean over 3 seeds).}
\label{tab:app_50task}
\end{table}

\paragraph{Scaling to ViT-L/16.}
Table~\ref{tab:app_vitl} reports results for a pretrained ViT-L/16 backbone over three seeds. We again omit SD-LoRA for computational reasons. SPACE ranks second among the four methods on all three benchmarks and outperforms BiLoRA on all six metrics, while using $13\times$ fewer trainable parameters than InfLoRA. Extending SPACE beyond ViT architectures remains future work.

\begin{table}[t]
\centering
\small
\setlength{\tabcolsep}{3.5pt}
\begin{tabular}{lccc}
\toprule
Method & CIFAR-100 & IN-R & IN-A \\
\midrule
InfLoRA  & 91.80 / 87.74 & 84.93 / 80.27 & 75.03 / 65.83 \\
EWC-LoRA & 92.42 / 88.44 & 80.34 / 74.80 & 72.02 / 62.34 \\
BiLoRA   & 89.74 / 84.73 & 71.68 / 66.31 & 61.29 / 52.62 \\
SPACE (Ours) & 91.84 / 88.32 & 81.06 / 76.78 & 73.06 / 64.58 \\
\bottomrule
\end{tabular}
\caption{10-task CIL results on ViT-L/16 ($\overline{A}\,/\,A_T$, \%, mean over 3 seeds).}
\label{tab:app_vitl}
\end{table}

\subsection{Spectral Baselines and Update Design}

\paragraph{Matched comparisons with spectral PEFT methods.}
SVFT~\cite{svft} targets single-task fine-tuning and SVFCL~\cite{svfcl} targets few-shot CIL with a distinct classifier and training protocol. To isolate the effect of the update parameterization, we adapt both methods to our task-state-free CIL protocol on 20-task sequences. Table~\ref{tab:app_spectral} compares SPACE with the adapted baselines. SPACE performs similarly to SVFCL on CIFAR-100, better on ImageNet-R, and worse on ImageNet-A. Relative to SVFT-CIL, SPACE performs similarly on CIFAR-100 and ImageNet-R and substantially better on ImageNet-A.

\begin{table}[t]
\centering
\small
\setlength{\tabcolsep}{4pt}
\begin{tabular}{lccc}
\toprule
Method & CIFAR-100 & IN-R & IN-A \\
\midrule
SVFCL    & 89.6 / 85.0 & 73.3 / 67.7 & 64.2 / 53.3 \\
SVFT-CIL & 90.3 / 85.6 & 73.3 / 68.0 & 60.0 / 49.6 \\
SPACE (Ours) & 89.8 / 85.2 & 74.1 / 67.8 & 63.7 / 51.0 \\
\bottomrule
\end{tabular}
\caption{Comparison of adapted spectral parameterizations on 20-task sequences under the task-state-free protocol ($\overline{A}\,/\,A_T$, \%).}
\label{tab:app_spectral}
\end{table}

\paragraph{Additive vs.\ multiplicative diagonal updates.}
Table~\ref{tab:app_diag_form} compares additive and multiplicative diagonal updates under the same SPACE framework on 10-task benchmarks. Additive updates yield slightly higher average incremental accuracy across all three datasets, whereas multiplicative updates achieve higher final accuracy on ImageNet-A and better preserve pretrained ImageNet zero-shot/classification retention after ImageNet-R adaptation ($81.0\%$ vs.\ $80.5\%$).

\begin{table}[t]
\centering
\small
\setlength{\tabcolsep}{3.5pt}
\begin{tabular}{lccc}
\toprule
Diagonal Update & CIFAR-100 & IN-R & IN-A \\
\midrule
Additive       & 91.72 / 87.35 & 78.59 / 73.13 & 67.95 / 56.11 \\
Multiplicative & 91.44 / 87.06 & 77.79 / 72.97 & 67.62 / 56.66 \\
\bottomrule
\end{tabular}
\caption{Comparison of additive and multiplicative diagonal updates ($\overline{A}\,/\,A_T$, \%).}
\label{tab:app_diag_form}
\end{table}

\paragraph{Sensitivity to support-selection sample size.}
We evaluate the effect of the selection batch size used for Eq.~(13) over three seeds. We compare random selection, 32-sample selection, and full-data selection. In that order, the average incremental accuracies on ImageNet-R are $77.31\%$, $77.79\%$, and $77.96\%$. The corresponding values on ImageNet-A are $67.23\%$, $67.62\%$, and $67.21\%$. Using 32 samples to score pairs outperforms random selection on both benchmarks and costs substantially less than scoring the full dataset. With this batch size, accuracy approaches that of full-data selection on ImageNet-R and exceeds it on ImageNet-A.

\paragraph{Dataset-dependent effects of basis and tangent pairs.}
Across our ablations, the pretrained SVD basis provides weight-aligned coordinates with modest gains over a fixed random basis ($0.45\text{--}0.54$~pp in $\overline{A}$ and $0.09\text{--}0.31$~pp in $A_T$ in Figure~5). Adding gradient-guided tangent pairs to the diagonal-only variant yields gains of $+0.84/+0.39$~pp on ImageNet-R and $+0.87/+0.49$~pp on ImageNet-A ($\overline{A}/A_T$). The gains from adding pairs and from gradient guidance are more pronounced on these two benchmarks than on CIFAR-100. These results suggest that sparse off-diagonal coupling adds plasticity at little parameter cost.

\section{Extended Related Work}

\paragraph{Relation to BiLoRA.}
BiLoRA~\cite{bilora} satisfies $s_t=\varnothing$ through its fixed Fourier bases, but it does not study task-state-free CIL directly or analyze what governs stability and plasticity without task history. To limit interference, it relies on approximate orthogonality across sessions via random frequency supports. As sessions accumulate or distribution shifts grow, such random separation becomes less effective at balancing retention and adaptation. SPACE controls functional drift by combining diagonal modulation with sparse off-diagonal couplings. SPACE uses fewer trainable parameters than BiLoRA. It performs better under distribution shifts, on longer sequences, and with larger backbones (Tables~2--4, \ref{tab:app_50task}, and~\ref{tab:app_vitl}).

\paragraph{Comparison with continual model merging.}
Merging a SPACE update into the current checkpoint is analogous to folding a LoRA residual into the backbone. Continual model-merging methods differ in how they train and what they retain. MagMax~\cite{marczak2024magmax} trains sequentially and keeps a running task vector for merging. OPCM~\cite{tang2025opcm} merges independently fine-tuned task models without continual retraining. SPACE learns from each session in sequence without retaining external task vectors or separate source models.

\end{document}